# Executable Ontology: Assessing Applicability Limits on a Complex Temporal Task

Alexander Boldachev
boldachev@gmail.com
https://orcid.org/0000-0002-7259-2952

## Abstract

The aim of this work is to demonstrate that executable ontologies (using the boldsea system as an example) are applicable to a complex temporal task typically addressed with specialized software. *boldsea* is an event-based engine designed to interpret executable models of business logic written in the declarative language *BSL* (boldsea Semantic Language). The task was selected from clinical practice for its high complexity and formal verifiability: from a stream of records that arrive late, the system must recognize two diseases and the link between them, revising conclusions it has already made. All the stated requirements are implemented in BSL models without domain-specific operators and without an external solver. The results were verified on the open MIMIC-IV Demo dataset and on synthetic patient histories. The BSL solution is compared with alternative implementations of the same task and with competing classes of technology. The advantages, limitations and computational cost of the approach are stated. The models, scripts and checks were written by LLM agents. This is an engineering study: it assesses the expressiveness of BSL and whether the requirements can be met on real data streams, not the clinical validity of the diagnoses.

## 1. Executable ontology: the boldsea architecture and the BSL language

Traditional ontologies represent even dynamic domains as static graphs of concepts, properties and relations. The behavior of the system is defined by external code (handlers, queries, solvers) executed over the graph, so knowledge of the domain ends up split between the semantic description and the algorithms. An *executable ontology* closes this gap: the dynamics of the domain are described by semantic models, and the result of applying them is recorded as a change to the graph itself—the addition of new nodes. The models are not compiled into code; a dedicated engine interprets them directly. The subject-event approach of boldsea and the BSL language, which implement the concept of an executable ontology, are described in [1]. Below is the minimum about boldsea/BSL needed for the rest of the paper.

**Event.** The unit of record in boldsea is an event `Base: Type: Value` with mandatory metadata fields: who recorded it (`Actor`), according to which model (`Model`), on the basis of which events (`Cause`), and when (`Date`). Every event refers to one existing event (`Base`) and may refer to its conditioning events (Cause), so events form a directed acyclic graph (DAG). The event graph is append-only: every change in the state of the system—an actor's action or the recording of a value—is written as a new event in accordance with one of the models. Retracting a value is also an event; it removes the fact from the current state but leaves it in the graph.

**Vocabulary.** Every entity a model operates on is first declared in the vocabulary, as events of the graph that give its name and value type:

```
Attribute: Individual: observedAt
: DataType: DateTime
Relation: Individual: baselineObservation
: Range: Observation
```

**Model.** A model is a set of events that describe the properties of a concept and the restrictions on them. The main restrictions are Permission (which actor may create the record), Condition (under what condition the record is allowed), ValueCondition (which value is allowed), SetValue (the expression that computes the value automatically) and Immutable (the value does not change).

Concepts, models, properties and restrictions are the semantic primitives of BSL; from the structure they define, the engine builds the dependency graph between expressions in advance. For writing rules and processing data, BSL provides arithmetic and string operators and operators on collections.

Below is a fragment of one of the project's models: a measurement record and a rule that counts the preceding measurements of the same patient within a 48-hour window.

```
Observation: Model: Model Creatinine
: Attribute: observedAt
:: Permission: dataFeed
:: Immutable: 1
: Attribute: availableAt
:: Permission: dataFeed
:: ValueCondition: $Input >= $$.observedAt
: Attribute: value
:: Permission: dataFeed
: Attribute: n48h
:: SetValue: Count($($Model == "Model Creatinine", patient == $.patient,
     observedAt < $.observedAt,
     DateDiff($.observedAt, $It.observedAt) <= @("AKI Settings").window48h))
```

Colons (:) mark the nesting level (a nested event refers to its parent as Base); the expression `$(…)` is a query to the graph; line breaks are added for readability.

A rule is composed of vocabulary terms and reads almost like a natural-language definition: "the number of measurements of the same patient made no more than 48 hours before the current one". This is the practical meaning of the term "semantic model": a domain specialist, an engineer and an LLM read it equally well (§ 7). Moreover, the engine directly executes the very same model text read by humans and LLMs.

**Execution**. Execution is based on an event-driven *dataflow* architecture: writing a new event to the graph activates the expressions that depend on it; the computed values are written as new events and activate the next expressions in the chain; propagation stops when values stop changing. The model developer does not write event handlers and does not specify the order of steps; they define only the conditions and restrictions of the model under which domain events are produced. Four features of the execution mechanism implemented in boldsea can be singled out:

- the justifications of a conclusion are filled in by the engine: the events read by the SetValue expression are written to the Cause field;

three-valued logic is used: a comparison with a missing value yields "unknown", not "false"; if SetValue returns "unknown" (undefined) or an empty result, the previous conclusion of that rule is retracted;

- repeating an equal value creates no event and triggers no recomputation;
- the result of a computation has the same representation as a source record, so another rule—including a rule of another model—reads it as an ordinary property.

These features produce the behavior that is tested in the project. For example: suppose one rule has computed a date and another rule has used it in a calculation; if information arrives that changes the date, the engine must recompute both values and keep the previous versions in the graph together with their justifications (Fig. 1). This behavior is built into the semantics of BSL from the start; it was not added for the task considered here.

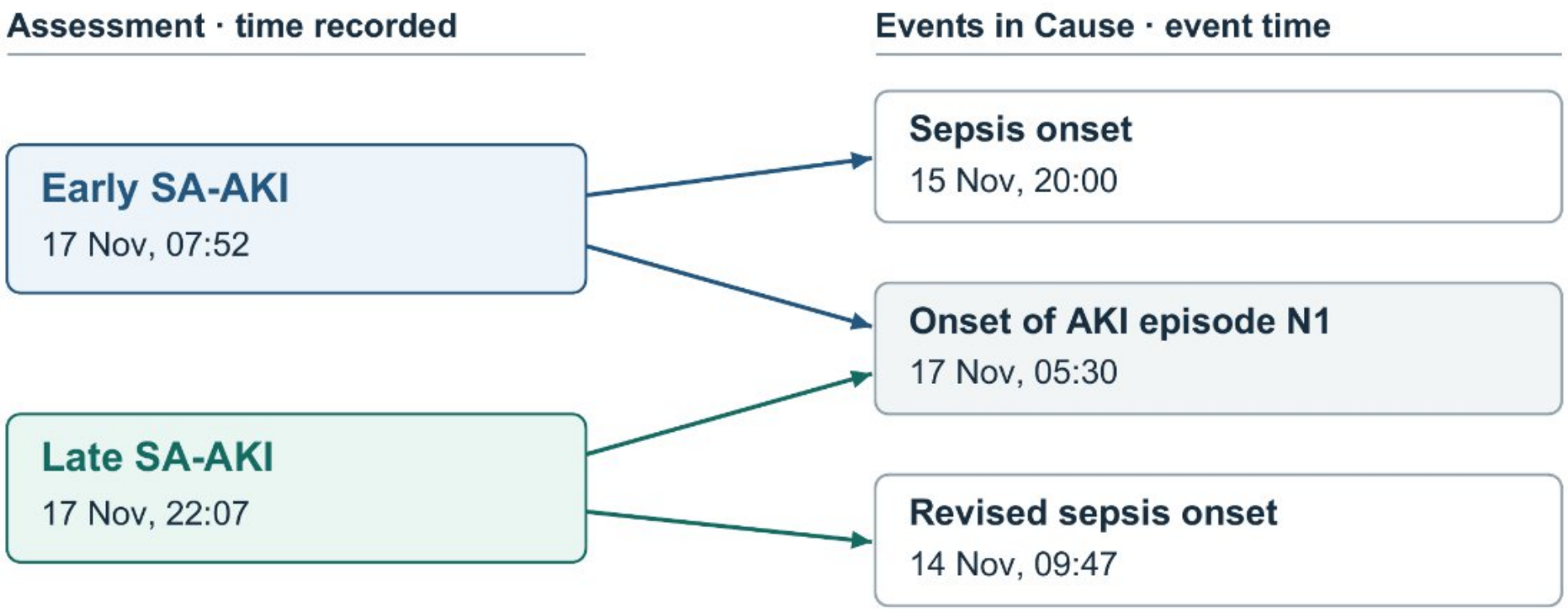

*Figure 1. A fragment of the event graph from the experiment in § 5. On the left is the time at which each version of the derived value was recorded. The arrows lead to the two dates in its Cause field. On revision one reference changed; the other leads to the same event in both versions.*

**Interface.** The engine's user interface is described by BSL models in the same way as any domain: the states of on-screen objects (tables, cards and form elements) are stored in the event graph. The appearance of new events updates the interface without reloading the page, by the same dataflow recomputation that executes the rules of the domain logic (Fig. 2). In the project the interface serves as an inspection tool: the card of a conclusion shows which records it is based on.

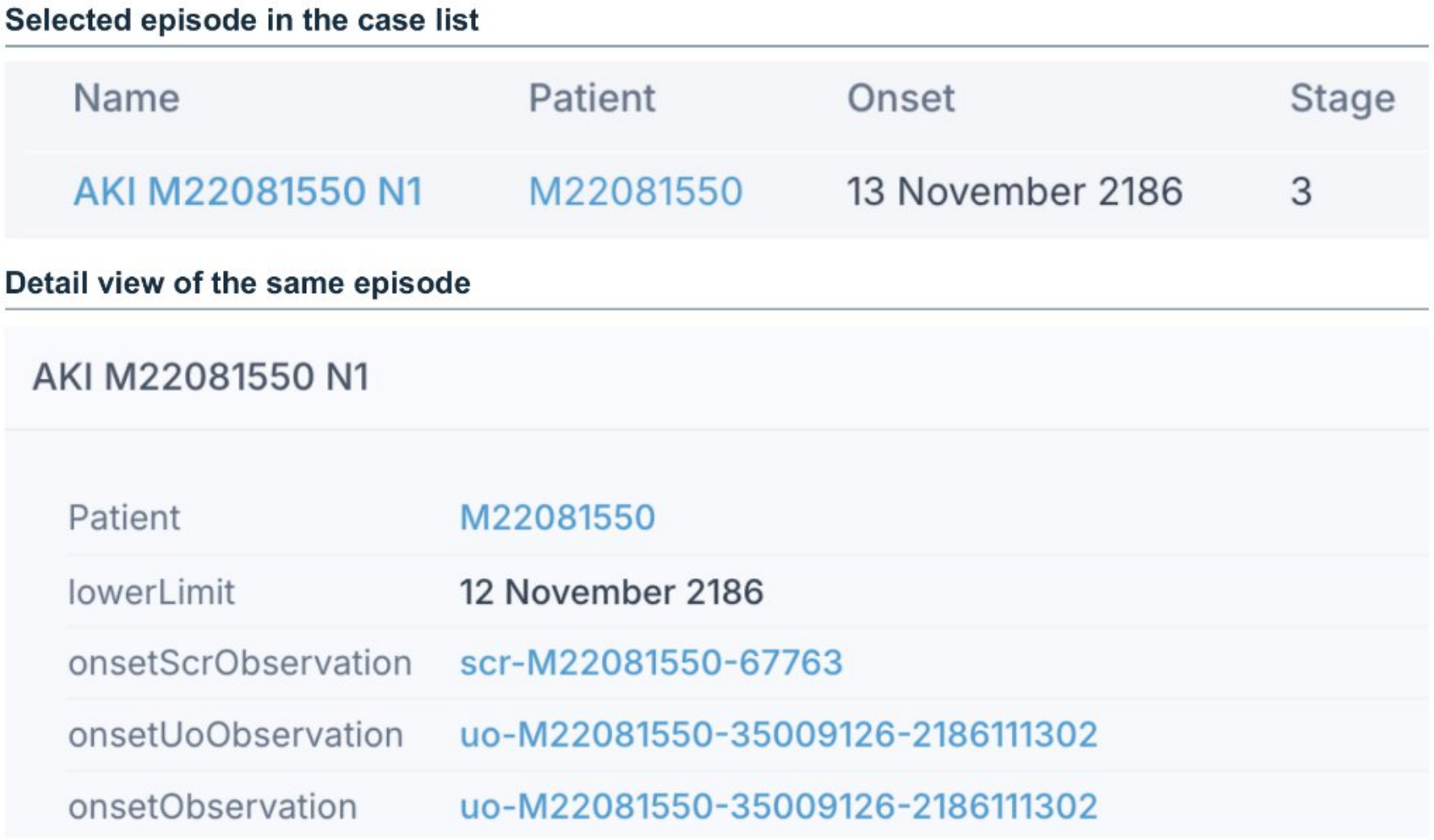

**Selected episode in the case list**

| Name | Patient | Onset | Stage |
| --- | --- | --- | --- |
| AKI M22081550 N1 | M22081550 | 13 November 2186 | 3 |

**Detail view of the same episode**

AKI M22081550 N1

| | |
| --- | --- |
| Patient | M22081550 |
| lowerLimit | 12 November 2186 |
| onsetScrObservation | scr-M22081550-67763 |
| onsetUoObservation | uo-M22081550-35009126-2186111302 |
| onsetObservation | uo-M22081550-35009126-2186111302 |

*Figure 2. The interface of a running boldsea node with the models and data loaded. Top: an episode in the list; bottom: a fragment of its detail card. The fields of the card refer to the individual records from which the episode was recognized.*

## 2. Choosing and stating the test task

boldsea has previously been tested on models of decision-making systems [2], game worlds [3] and robot control [4], as well as many standard business processes [5]. The new stage of testing required a task that meets four criteria:

1. *High complexity*. The data are incomplete and arrive late; conclusions depend on one another; a late record alters conclusions that have already been emitted and used downstream.
2. *A formally verifiable answer.* The inference rules are published as definitions with thresholds and intervals, so that the result can be checked by an independent program.
3. *Comparability with other solutions.* Open data and independent reference implementations are available.
4. *A domain far from business applications.* This is necessary to test the generality of the approach.

A task from clinical practice meets these criteria: modeling the course of diseases from medical records. For the test, three interrelated clinical models were implemented in BSL and executed over the stream of records in the order in which the records became available:

- A: *acute kidney injury (AKI)* by the KDIGO criteria [6];
- B: *sepsis* by the Sepsis-3 criteria [7];
- C: *sepsis-associated AKI (SA-AKI)* by ADQI 2023 [8].

The dataset is the open MIMIC-IV Clinical Database Demo 2.2 [9]. For each admission there is a stream of heterogeneous records: measurement results, interventions, prescriptions. Every record has two timestamps: when the observation was made and when it reached the system (for example, the result of a morning measurement may become available later than that of an afternoon one).

- Model A uses measurement results to identify episodes of the disease, their stages and boundaries. There may be several episodes in one admission, because AKI can resolve and occur again.
- Model B determines whether sepsis has occurred and records the time of its onset.
- Model C does not read primary records: from the outputs of models A and B it selects the AKI episode linked to the onset of sepsis and assigns it to one of two categories—"early" (interval up to 48 hours) or "late" (over 48 hours and up to 7 days).

Some boundaries of the definitions are made precise in the models as explicit assumptions. Clinical aspects and limitations are discussed in § 8. The flows of records and conclusions between the models are shown in Fig. 3.

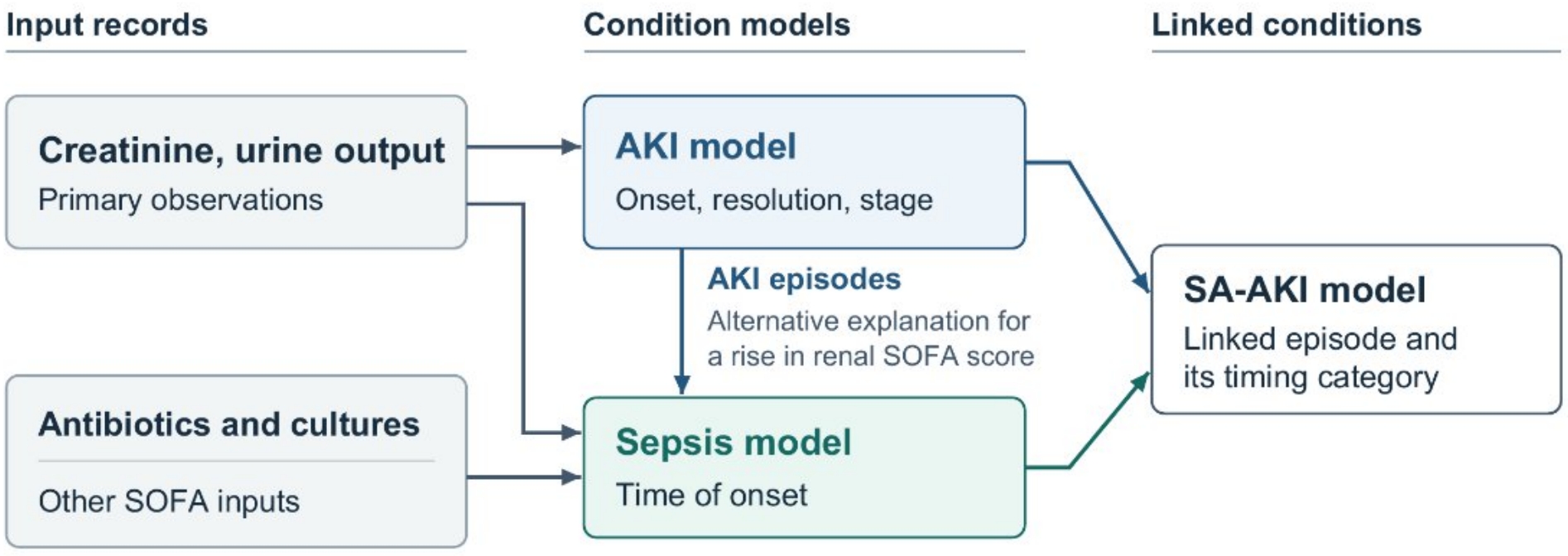

*Figure 3. Arrows show the transfer of data.*
*Primary measurements go directly to models A and B. Model B additionally reads the episodes of model A. Model C reads only the outputs of models A and B.*

The main difficulty of the task is not the calculation over a complete history but behavior over time. The system must answer three questions: what follows from the data known now; what answer it gave at a given moment in the past; and what exactly changed, and why, when a late record arrived.

# 3. Requirements the task places on model execution

The task places six requirements on the execution environment. Each requirement is stated so that it can be checked on a given input scenario by an observable criterion. The table below is used in three later sections: implementation (§ 4), verification (§ 5) and comparison (§ 6).

| No. | Requirement | Observable criterion |
| --- | --- | --- |
| R1 | *Revision on late data.* A record about the past arrives after a conclusion has been made; dependent conclusions are revised without a restart. | It is visible which derived values were changed or retracted and which versions preceded them. |
| R2 | *Justifications of a conclusion.* Each version of a conclusion retains an explicit data link to the records from which it was derived. | From a changed value, a path can be traced to the known change in the input data. |
| R3 | *"Unknown" ≠ "no".* A lack of data is distinguished from a negative result; a negative conclusion ("no") is formed when the waiting window expires, even if no new data arrive. | The statuses "open" (pending), "not assessable" and "criterion not met" differ wherever the rule specifies. |
| R4 | *State known at time t.* Conclusions can be obtained as they were in the past, including those revised later. | An as-of slice of the log coincides with a separate execution stopped at time $t$. |
| R5 | *Several time scales.* Intervals are computed in observation time; a record affects conclusions from the moment it arrives. | Until the record arrives the conclusion stays as it was; after arrival it is recomputed using the record's observation time. |
| R6 | *Linked models.* Several models read shared records; the conclusion of one is the input of another; a revision passes across the model boundary. | Correcting a date in one model changes a category in another. |

Taken separately, none of these requirements is new: stream processors handle late data, bitemporal databases keep history, truth maintenance systems keep justifications. The difficulty is that the requirements must hold together, in one system: otherwise a revised conclusion loses either its history or its justifications.

# 4. Implementing the requirements in BSL

## 4.1. Mapping requirements to BSL mechanisms

The three columns of the table answer different questions: what the developer describes in the model, what the general-purpose engine does, and which functions are handled by external scripts.

| No. | What is written in the model | What the engine does | What is outside BSL |
| --- | --- | --- | --- |
| R1 | A `SetValue` rule that refers to the values it needs. Neither late arrival nor recomputation is described in the rule. | Tracks dependencies, recomputes the affected expressions, writes the new version, retracts the previous one. | — |
| R2 | Nothing beyond the rule itself; two modeling techniques (§ 4.4) make the justifications complete. | Fills `Cause` with the events the expression has read. | A program that reads the chain of justifications from the log. |
| R3 | Status as an explicit value: "found / not found", "met / not met / open"; comparison of the latest clock tick with the window boundary. | Three-valued logic of expressions; retraction of a conclusion on "unknown"; recomputation when a new clock tick appears—as for any other event. | The replayer writes clock-tick events to the graph. |
| R4 | Nothing. | Keeps all versions and retraction events in the log. | The replayer marks the operation number of each write and retraction; an external filter (about 100 lines of code) selects the events in effect at time $t$. |
| R5 | The two times are ordinary properties of a record; the invariant between them is a `ValueCondition`; current time is represented by clock-tick events in the graph governed by a clock model. | Date arithmetic in expressions. The current version has no built-in temporal facilities. | The replayer feeds records in order of availability. |
| R6 | A rule of model C reads the events written by models A and B like any others. | The same dependencies and recomputation; model boundaries do not exist for the engine. | — |

The middle column is the important one: in all six rows the same mechanisms from § 1 are at work (expression dependencies, event versions, `Cause`, three-valued logic). The engine has no mechanisms that are specifically temporal, medical or tied to this task.

## 4.2. Rule examples: time, linked conclusions, status

*Time (R5).* The current version of the language has a date type and date arithmetic but no built-in event-time windows, no watermarks and no dedicated valid-time axis. The passage of time is represented in the same way as all data—*by events in the graph*. Each advance of time is a separate clock-tick event: a new value is written to the `now` attribute of the clock object. The clock model allows such a record only to an actor with the `timekeeper` role and only if time increases monotonically:

```
Clock: Model: Model Clock
: Permission: timekeeper
: Attribute: now
:: Permission: timekeeper
:: ValueCondition: IsUndefined($$.now) || $Input > $$.now
```

A clock tick in the graph looks like any other event:

```
Sim Clock: now: <time t> ~ timekeeper
```

Three properties follow. The engine does not single out a clock tick among other events: rules that read `@("Sim Clock").now` are recomputed through the same dependencies as when data arrive. The clock tick goes into the `Cause` of any conclusion that relied on it, so the conclusion "the deadline has passed" refers to a specific event of the graph, not to a reading of the system clock. Finally, clock ticks remain in the log, and the passage of time is reproduced on replay together with the data.

*Linking two conclusions and revising the link (R1, R6).* The domain logic of model C takes 18 lines. Its two core rules are:

```
: Relation: saAkiCase
:: SetValue: MinBy(OrderBy($($Base == "AKICase", patient == $.patient,
     onsetAt >= DateAdd($.sepsisOnsetAt, -@("SA-AKI Settings").saAkiBefore),
     onsetAt <= DateAdd($.sepsisOnsetAt, @("SA-AKI Settings").saAkiWindow)),
     $It.$Value), $It.onsetAt)
: Attribute: saAkiTiming
:: SetValue: DateDiff(@.saAkiCase.onsetAt, $.sepsisOnsetAt)
     <= @("SA-AKI Settings").saAkiEarly ? "early" : "late"
```

The first rule selects, for the same patient, the AKI episodes (model A) that began within a specified window relative to the onset of sepsis (model B) and picks the earliest of them; sorting by episode identifier first (`$It.$Value`) makes the choice unambiguous when dates coincide. The second rule follows this link to read the onset date of the episode and compares the interval with the threshold. The query, the sort, the choice of the minimum and the date difference are general-purpose operations. The rules contain neither a handler for a late record nor explicit commands to update the previous conclusion: both dates are conclusions of other models, and when one of them changes, the engine recomputes both the choice of episode and the category.

*"Unknown", "no" and the expiry of a deadline (R3).* The status of the link is computed by a single expression:

```
: Attribute: saAkiStatus
:: SetValue: IsUndefined($$.sepsisOnsetAt) ? undefined
     : IsDefined($$.saAkiCase) ? "met"
     : DateDiff(@("Sim Clock").now, $.sepsisOnsetAt)
         > @("SA-AKI Settings").saAkiWindow ? "notMet" : "open"
```

While there is no suitable episode and the window has not expired, the status is "open". The negative status ("notMet") is formed when a clock tick beyond the window boundary is written to the graph: there are no new clinical data, the only new event is the clock tick itself, and it is this tick that is recorded in the justifications of the conclusion. If an episode with an onset inside the window becomes known later, this conclusion is revised by the general recomputation mechanism. If the sepsis onset date itself is retracted in model B, the status is retracted too.

## 4.3. The boundary between BSL models and auxiliary programs

The claim that there is no external solver can be verified only if the boundary between components is drawn clearly. That boundary is the prepared stream of input records.

| Component | What it does | Knowledge of the domain | Size |
| --- | --- | --- | --- |
| Adapter (Python) | Selects admissions according to the study protocol, maps source codes, converts units, splits interval records into hours. | The format and codes of the data source. No inference rules of the models. | 619 lines |
| BSL models | The whole path from a prepared record to the conclusions: episodes, stages, boundaries, onset dates, statuses, the link and its category. | All inference rules, thresholds and windows. | 466 lines of rules, 145 `SetValue` rules |
| Replayer (Node.js) | Loads the models into the engine, feeds records by availability time, writes clock-tick events to the graph, exports the log with | None | 409 lines |
| | operation numbers. | | |
| Log readers | An as-of slice at time $t$; the chain of justifications of a conclusion. | None | 100 and 265 lines |
| Reference implementations | Independent calculations in Python and SQL for cross-checking. | Their own versions of the same rules. | Not part of the inference path |

Besides the models, the full BSL code includes the vocabulary (474 lines of property declarations), descriptions of input records and settings (475) and the settings data (451): all of these are declarations, not logic. Thresholds and windows are stored in settings objects, not in rules, and are changed by writing an event.

A pinned build of the engine was used (`0efd484c`, recorded in the reproduction package). All operators that occur in the models are general-purpose: queries, aggregates, sorting, selection by minimum and maximum, arithmetic on numbers and dates, checks for the presence of a value. BSL contains no domain-specific elements.

## 4.4. Transferable modeling techniques

Some requirements are met by general BSL modeling techniques. Five such techniques were identified in the project; none of them is tied to medicine.

- *Search status.* An empty value is not a conclusion and has no justifications. The result of a search is therefore written as an explicit value "found / not found", whose justifications contain the window boundaries and the clock-tick event. "Did not arrive in time" in tasks with response deadlines is expressed in the same way.
- *Current conclusion and recorded decision.* A decision once announced must remain even if its justifications are later retracted. Next to the revisable property an immutable copy of it is created, together with a flag showing that the two differ—as required when auditing past decisions.
- *Justifications in* `SetValue`**.** References to properties inside a `Condition` determine whether a record is allowed but are not included in the `Cause` field. Any domain-critical condition is placed in the `SetValue` expression instead; otherwise there is neither retraction nor traceability.
- *Selection by link.* A minimum over a window written as a number loses the reference to its source record. Instead of the number, a link (relation) to the selected record is written (`MinBy` / `MaxBy`) with an explicit tie-breaking key, and the value is read through the link.
- *Primary copy.* Duplicates with equal value and time make the result depend on arrival order; the ambiguity is removed by a computed flag "there is no duplicate record with a smaller identifier".

# 5. Experimental verification of the implementation

## 5.1. An example: revising a conclusion on a late record

A single experiment demonstrates R1, R2, R4, R5 and R6 at once. In the admission considered, an AKI episode (model A) began on November 17 at 05:30. By the time it was recognized, model B had dated the onset of sepsis to the evening of November 15, and model C recorded the category of the link.

| When the category was recorded (model clock) | Sepsis onset (model B) as known at that moment | Onset of the AKI episode (model A) | Interval | Category |
| --- | --- | --- | --- | --- |
| November 17, 07:52 | November 15, 20:00 | November 17, 05:30 | 33 h 30 min | early |
| November 17, 22:07 | November 14, 09:47 | November 17, 05:30 | 67 h 43 min | late |

At 22:07 a delayed record arrived that referred to the morning of November 14. On its basis model B shifted the computed onset date of sepsis earlier. The episode selection window shifted; the earliest episode in it remained the same AKI episode (model A), but the interval exceeded the 48-hour threshold (Fig. 4). In *a single write operation* the engine wrote the refined date, retracted the early category and wrote the late one. Both versions of the category remain in the log; each refers to the same episode of model A and to the version of the model B sepsis onset date from which it was computed (Fig. 1). A query to the log as of noon on November 17 returns the early category; a query as of 22:08 returns the late one.

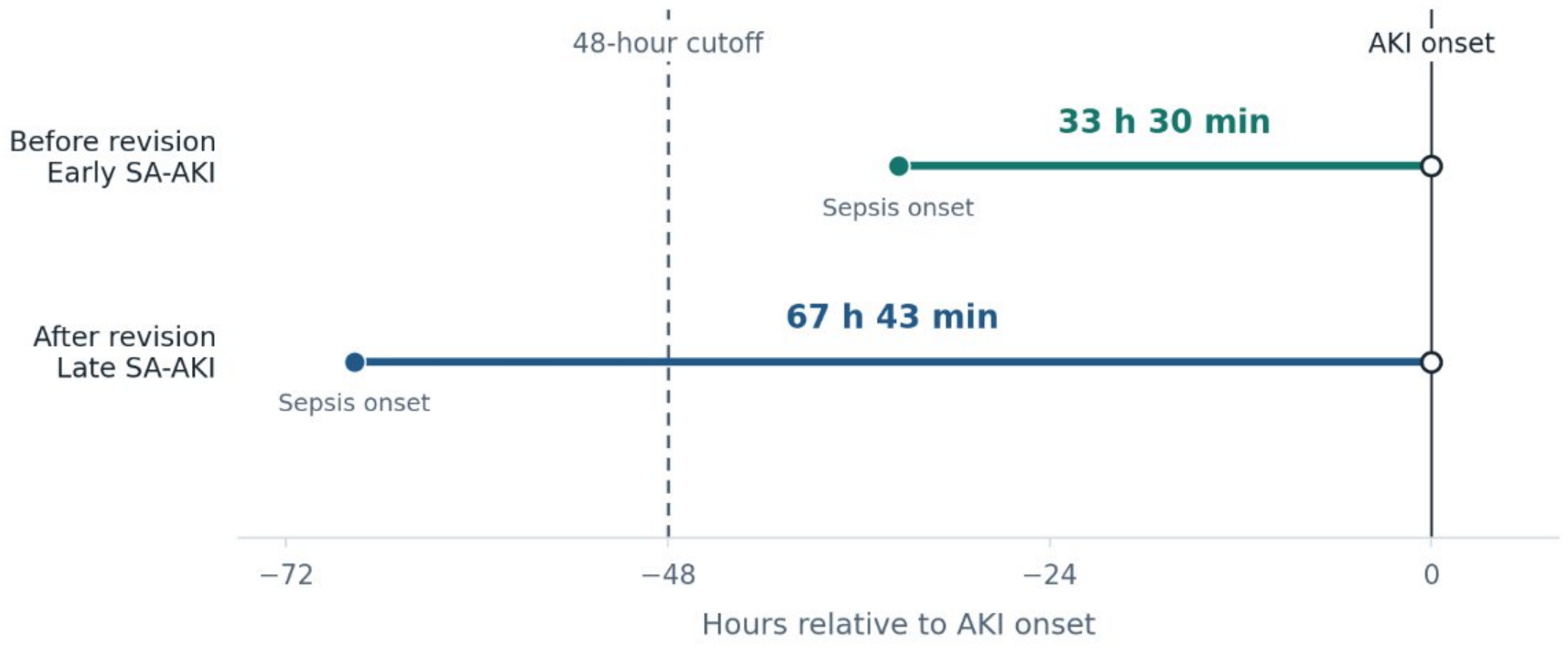

*Figure 4. Event time relative to AKI onset (model A). The interval from sepsis onset grew from 33 h 30 min to 67 h 43 min, crossing the 48-hour cutoff.*

In this experiment the final result is the same with and without the delay. Only the history differs: comparing final answers alone would not reveal that a different category was in effect for half a day.

## 5.2. The checks and their results

The verification data comprise 257 admissions of 98 patients from MIMIC-IV Demo (18 of 275 were excluded by criteria fixed in advance) and synthetic patient histories, in which individual records can be changed while the rest stay the same.

| Requirement | Experiment | Result |
| --- | --- | --- |
| R4 | 200 time points in 20 admissions: an as-of slice of the full log compared with a run stopped at the same moment. | The sets of recorded and active events coincide in 200 of 200. At six points the slice returned a conclusion that was revised later. |
| R2 | 48 variants of 30 synthetic patient histories with a known correction of one to three records. | All 874 property differences are linked through their justifications to at least one changed record; 38 differences required comparing the two runs. |
| R1, R6 | 36 pairs with one record delayed and the rest unchanged. | The sepsis onset date (model B) shifted in 32 pairs. 12 replacements of derived values refer to the new date: two immediate changes of category, seven window closures on a clock tick, three status transitions. |
| R3 | The "not assessable" statuses of model B compared with a reference calculation in Python that follows the *mimic-code* conventions. | Of 72 conclusions with the status "not assessable", 56 belong to cases with no positive result in the reference calculation, which does not distinguish a lack of data from a negative answer. |
| R5 | The end-to-end example; separately, a run of model A on 257 admissions with artificial delays of up to a day. | In the example, a record with domain time November 14 affected conclusions from 22:07 on November 17. Under delays and reordering of records, depending on the delay scenario, the final outcome changed in 3 to 23 of the 257 admissions (a limitation, § 6.4). |
| Structure | The graph of justifications of each of the 257 admissions. | All references resolved; there are no cycles. |
| Domain calculation | BSL compared with an independent Python calculation on 200 synthetic patient histories. | Maximum stage and number of episodes coincided in 200 of 200; the time of the first transition differs by no more than 0.62 h. |

Two comments on the table are in order. The slices test the reconstruction of state from *the stream actually fed in*: if a prepared record already contains a field from the future, the slice contains it too; the complete separation of the two times in the input data is the responsibility of the adapter, not the engine. The comparison of model B with the reference calculations on real data shows a one-sided discrepancy: sepsis was identified in 56 admissions by both the BSL model and the Python reference calculation, in 31 by the BSL model alone, and in 0 by the reference calculation alone. In 29 of the 31 cases, the discrepancy arises because the reference calculation is restricted to a single care unit type (ICU stays), and in 2 cases because of its hourly discretization.

# 6. Comparing BSL with alternative solutions

## 6.1. The criterion of comparison

The observable behavior of § 5 can be obtained by different methods and technologies. A comparison in terms of "supported / not supported" is uninformative here: any behavior can be implemented in a general-purpose language. The meaningful question is *where the work is done*. For each requirement there are three possibilities:

- *platform (built-in)*—the system itself does the work from the developer's declaration;
- *external infrastructure*—code is needed that contains no knowledge of the domain (feeding data, the clock, reading history);
- *application-level solver*—the developer programs the domain inference itself or its recomputation: which results are affected by a correction, how to keep the previous version, what to record as justifications.

The third category is the most costly: it is code that has to be written anew for every model and verified separately. The same scale applies to BSL (table in § 4.1): R1 and R6 are provided by the platform; R2, R3, R4 and R5 by the platform plus external infrastructure (reading the chain of justifications, writing clock ticks, operation numbering, feeding records); there is no application-level solver.

## 6.2. Experimental comparison with SQL and Python implementations

All three implementations were run on the same data, which gives a direct experimental comparison.

| | BSL | SQL definitions (*mimic-code*) [10] | Bitemporal table in Python |
| --- | --- | --- | --- |
| Mode | As records arrive | Over the complete, finished history | As records arrive |
| Recomputation on a late record (R1) | The engine, from rule dependencies | Not supported: the full query must be re-run | Application code explicitly specifies which hourly buckets to recompute |
| Justifications of a version (R2) | Cause, filled in by the engine | None | Written by the program |
| "Unknown" ≠ "no" (R3) | Status in the rule | Absence of data yields "no" | Has to be programmed |
| Previous answer (R4) | The log and an external filter | None | A table of versions |
| A second model built on the outputs of the first (R6) | One more rule | One more query over the complete history | Not implemented |
| How the correctness of recomputation was checked | Slices compared with stopped runs | — | Full recomputation at 22,656 points |

The SQL definitions are the reference for the domain result on a complete history, and that is how they were used in the project. They do not solve the problem of behavior over time and are not meant to. The bitemporal table does solve it, and for R4 it is more convenient than BSL: the query "as it was known at $t$" is built in there. But all recomputation in it is implemented in application code, including the rule that determines which results are affected; that is why it had to be checked by full recomputation at every point. In BSL there is no such code and hence no such class of errors.

## 6.3. Comparison with classes of competing technologies

For the remaining solutions the comparison is analytical, based on publications and official documentation. Eight classes were considered: stream processing and incremental computation, temporal databases, event logic, truth maintenance and data provenance, semantic technologies, clinical standards and temporal abstraction, definition libraries, and general-purpose platforms. The overall result: each class covers part of the requirements, but in the scenario of § 5 leaves to the developer either the recomputation of the derived conclusion or access to the previous answer and its justifications. What each class solves and what it leaves, and how individual systems rate against the six requirements, is given in Appendix A.

For the three closest related systems, the table below summarizes which operations of the scenario are documented.

| Solution | Updating the derived conclusion | The answer in effect before the correction | Justifications of the previous answer |
| --- | --- | --- | --- |
| boldsea/BSL | The engine recomputes the dependent expression. | The log with operation numbers, an external filter. | The `Cause` of each version. |
| Materialize [11] | The materialized view is maintained incrementally. | Reading as of a logical time within the configured history retention period. | The subscription interface does not indicate from which input rows a result row was obtained. |
| RTEC / RTECinc [12, 13] | Queries are re-evaluated within a window; in RTECinc, only the affected ones. | Not shown in the cited works. | Justifications of a retracted version would have to be recorded separately. |
| KBTA / RÉSUMÉ [14, 15] | Intervals are created and retracted; dependencies are maintained by a truth maintenance system. | Revision of the base is described; state as of the time of issue is not demonstrated. | Dependencies are documented; whether they survive retraction is an open question. |

KBTA/RÉSUMÉ is the closest predecessor for the task itself and at the same time a specialized method of temporal abstraction. BSL was developed as a language for modeling actions, yet it made it possible to describe the same class of temporal tasks using general-purpose constructs.

## 6.4. Advantages, limitations and computational cost of BSL

### Advantages

1. *A rule is a declaration of a dependency.* Recomputation, writing a version, retraction and justifications are handled by the engine. The developer does not need to write and verify application code that determines which conclusions are affected.
2. *A conclusion is an event like any record.* A model built over the outputs of another model consists of ordinary rules: 18 lines for model C, with no integration code.
3. *Revision does not destroy history.* According to the analysis of publications (Appendix A), in the systems considered automatic revision usually replaces the previous conclusion, and where history is kept, recomputing derived values is left to application code. In BSL both properties follow from the structure of the graph.
4. *"Unknown" is distinguished from "no" at the level of the language.*
5. *The model is semantic: it is written in terms from the domain vocabulary.* A rule is checked against the text of the source definition directly; a domain specialist and an LLM can read it; and what is executed is that same text, not a translation of it into code.

6. *Model, data and interface are in one graph and one language.* A rule can be changed on a running system and the result queried by the same means; work with LLMs is built on this (§ 7).

## Limitations

1. *The current version has no built-in temporal facilities.* Windows and the invariant of the two times are modeled; clock-tick events are written by the external replayer; reading a past state requires the replayer's operation numbers and an external filter. Expressions of the language see only the current state. This is a limitation of the implementation, not of the semantics: the event graph already stores everything needed—clock ticks, versions and retractions. Generation of clock ticks by the engine itself and temporal queries in expressions are planned as mandatory facilities for modeling temporal systems.
2. *Completeness of justifications is not guaranteed by the engine.* In the main run, 27 active computed events of model B have empty immediate justifications. In the check of model A on synthetic histories, in 109 cases the justifications changed while the value did not; no new version is created in that case, and the current justifications of the value are recovered by analyzing the log, not from the `Cause` field.
3. *Dependence of current conclusions on arrival order.* History depends on order by construction; the requirement concerns only active conclusions. The BSL engine does not reorder input events by observation time, so independence of the final conclusion from the arrival order of records has to be ensured by the model author. For the project's models it is not proven but tested by runs with reordering and delays; depending on the delay scenario, the final outcome changed in 3 to 23 of the 257 admissions.
4. *Silent omissions of a conclusion in three-valued logic.* A comparison with a missing field yields "unknown", and the conclusion is not created, with no error message. Such omissions are detected by a graph coverage check, not by execution (§ 7.3).
5. *Dependence on the timestamps of the source.* If an input record does not carry both timestamps, requirement R5 cannot be met.
6. *No standardization and no external deployments*—unlike SQL:2011, FHIR or Flink.

## Computational cost

Processing 257 admissions with the three BSL models took 305 s with six parallel workers. One pass of the bitemporal Python table over the same admissions took about 8 s, and about 70 s including the full verification recomputation. The computations differ in composition (three models with a full graph of justifications versus one table for model B), so an exact ratio does not follow from these data, but the order of magnitude is clear: in this experiment, interpreting the model while recording the justifications of every value took roughly an order of magnitude more execution time than a specialized program.

This gives a criterion of applicability. For high-throughput processing of a large stream under settled rules, a stream processor or SQL is preferable. BSL is justified where rules change, models rely on one another's conclusions, and the system is required to produce a previous answer and its justifications—that is, where cost is determined not by execution time but by the volume and verification of application recomputation code.

# 7. Developing BSL models with LLM agents

## 7.1. Division of roles

All technical work in the project was done by LLM agents: the three BSL models, the adapter, the replayer, the reference implementations in Python and SQL, the verification scripts, the reproduction package, the interface. At the time of counting, the agent's co-author signature was on 41 of the project's 43 commits. According to the session logs, all the work, including interaction with the workbench (§ 7.2) and the engine, totaled about 60 active session hours over 15 calendar days. The project lead set the goal, chose the option at branching points and made the architectural decisions. The role of domain expert was also played by an LLM in a separate session: it formulated the expected behavior for the test cases. No physician took part in the work.

Two methodological constraints made the result verifiable. The models were written from the texts of the published definitions; by project rule, the agents in the model development sessions did not read the code of the reference implementations or the specification of the synthetic patient history generator (the principle of information isolation, a "knowledge wall"). The claims to be checked and their numerical criteria were fixed before the run.

## 7.2. The development cycle on a running graph

Development was carried out on a *workbench*—a running boldsea node with a browser interface, to which an LLM agent (Claude Code) is connected via the Model Context Protocol (MCP). The agent reads the graph and writes events to it—models, data, interface elements; the project lead sees the same graph on screen (Fig. 5). The bulk runs of § 5 were done not on the workbench but through the replayer (§ 4.3), on the same engine running in memory.

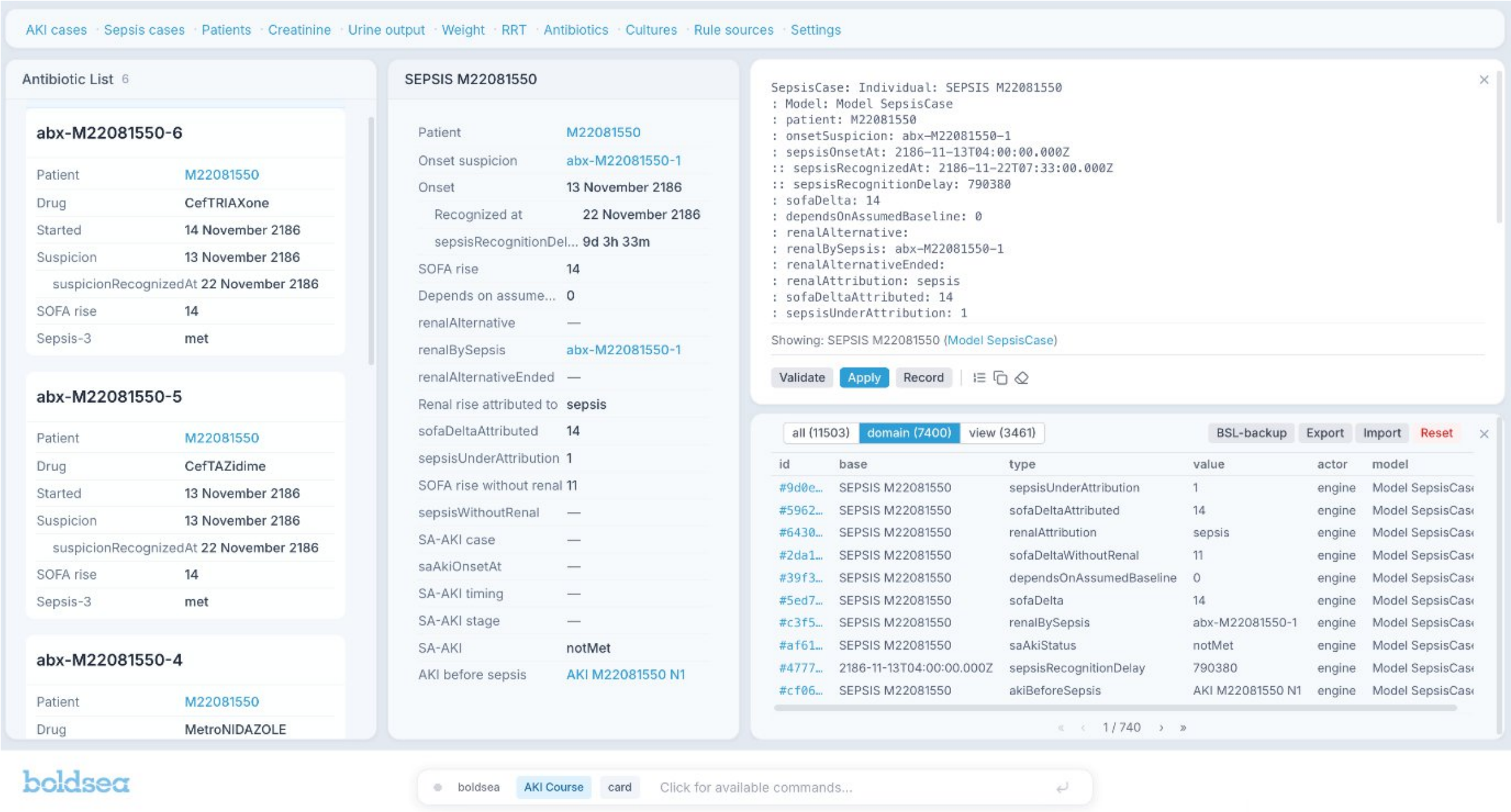

*Figure 5. The interface of the boldsea engine with the administration panel open (the BSL editor and the event graph monitor).*

BSL is a new language, and the agent writes in it from the specification it is given, which consists of a description of the language and of the modeling method. This is sufficient because BSL models are semantic: the syntax is compact, and the content of a rule consists of vocabulary terms whose meaning the agent takes from the text of the definition. Equally important, an executable model gives the agent feedback at three levels:

1. *Before writing.* The engine checks a batch of events in dry-run mode, without writing to the graph, and returns a rejection code that names the violated restriction: no permission, condition not met, value not allowed.
2. *From the text of the rule.* The model is semantic: a rule is written using domain vocabulary terms and reads as a structured statement of the source definition. An agent—including a reviewing one—compares the rule with the text of the definition directly; there is no need to reconstruct the intent from procedural code.
3. *From the graph of results.* Every conclusion is a typed event with a model and justifications. A check is written as a query to the graph: which properties were never computed, which conclusions have empty justifications, which objects a record is linked to.

One example illustrates the whole cycle. In one test case the first episode ended at stage 1; later an intervention began that should have belonged only to the second episode. A query to the graph showed that the intervention record was linked *to both episodes*, and the stage of the already finished first episode had risen to 3 (Fig. 6, left). Checking the new episode alone would not have revealed the error: the record was present there, as expected. The agent added an upper bound to the selection rule, loaded the corrected model onto the workbench and fed the same stream again. Two observations on the graph—the stage of the first episode stayed at 1, and the record is linked only to the second—serve as the acceptance criterion for the fix.

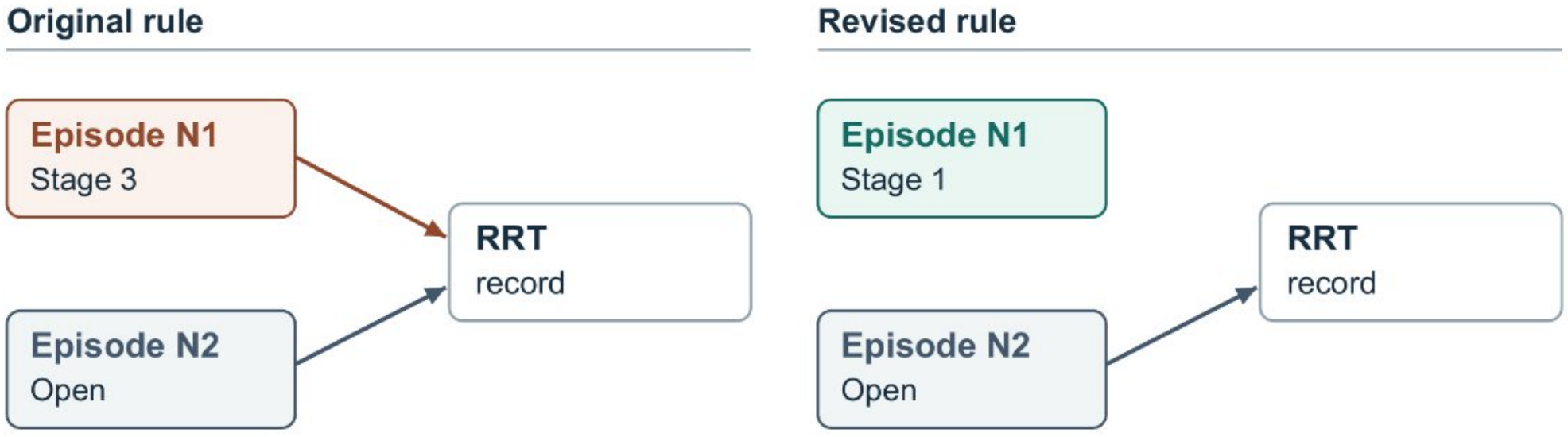

*Figure 6. Checking an episode boundary on the same stream of events before and after the rule was fixed.*

The agent changes the interface (§ 1, Fig. 2) in the same way as the rules—by writing events to the graph. In one session, after checking the models, the agent extended the interface of the running workbench in a single operation of 32 events: it added two missing cards and registered them in the layout. No restart and no separate build were needed.

## 7.3. Typical LLM errors and how they are detected

In the course of the project, 27 errors introduced by LLMs were recorded. Among the errors in the models, four typical classes stand out, and each has its own means of detection.

*A gap in the justifications:* an object is created, but the condition of its creation is not in `Cause`. Such errors are found by the static validator and by a query to the graph for conclusions with empty justifications.

*A silent omission of a conclusion in three-valued logic:* a field is compared with a string; for records without that field the comparison yields "unknown", and the conclusion is not created, with no error message. No runtime error occurs, and the static validator passes the rule. The defect shows up in the graph coverage report: the property in question is never computed across thousands of records.

*Dependence on arrival order* is the most frequent and the least visible class. A check placed in `Condition` instead of the value expression does not retract a fact already recorded, and the value is fixed depending on which records arrived first. Such a defect passes the validator, the structural checks and the comparison with the reference implementations. It is detected only by changing the order in which data are fed: the same history is submitted with records reordered or as a single batch, and the final state is compared with the result of the step-by-step run.

*Divergence from the source definition*—a lost or misunderstood rule, an arithmetic error. It is found by the independent reference implementation and by a check on the workbench by another agent.

The remaining defects concern verification scripts and documents; they were found by an audit.

Two observations follow. The validator checks the structure of the model, while substantive errors are found only on the graph of results. Knowledge is carried between sessions by the specification, not by the LLM: the `Condition` error recurred three days later in two new models, and a one-off fix becomes transferable only when it is written down as a rule in the methodological part of the language specification, which is passed to every subsequent agent session.

These checks have a fundamental limitation. The rules, the expected results and the checks themselves were proposed by an LLM. They show that the model executes the stated requirement exactly; they do not assess whether the requirements themselves are complete and correct—that needs an independent domain expert and a held-out validation set.

## 8. Clinical outlook: expectations and limitations

The result of this project is not a finished clinical tool. The models were not validated by a physician, the verification was done on a demonstration sample of 98 patients and on synthetic patient histories, and the system's conclusions record the formal fulfillment of published criteria on the records received; they are not clinical diagnoses. The system does not recognize a disease "earlier than the physician"; it records the moment at which a criterion turned out to be met on the data available.

Nevertheless, the subject-event approach on which the boldsea technology is based makes it possible to state four design principles for clinical analysis and decision-support tools:

- *The course of a disease as a temporal system.* A disease is represented not as a row of a summary table but as an episode that develops over time, with an onset date, stages, boundaries and a history of revisions, in which every conclusion refers to the records that support it.
- *Visible assumptions of the definitions.* Where a definition prescribes treating an unknown baseline value as normal, the conclusion is marked as resting on an assumption. The status "not assessable" is separated from "criterion not met".
- *The delay built into the criterion itself.* Separating observation time from the moment of recognition shows which part of the delay of a conclusion comes from the structure of the definition and which from the lateness of data.
- *Sensitivity of derived conclusions.* It is visible how refining one date changes the classification of the disease that depends on it.

A realistic next step for the technology with a physician's participation is not deployment but an experiment: choose a disputed temporal definition (for example, the boundary between the continuation of an episode and a recurrent episode), label pairs of de-identified histories in advance, formulate the rule together with an LLM and check it on the graph; held-out histories are assessed by a second specialist. Such an experiment would separate two questions that are not separated here: whether the model conveys the developer's intent exactly, and whether physicians agree with the definition itself.

# 9. Conclusion

1. *Technology.* An executable ontology is implemented by models in which the conditions under which facts arise are written together with the concepts and are executed directly. Executability is combined with semantic transparency: the models are built on a domain vocabulary and are equally accessible for interpretation by the engine, reading by an expert and generation by an LLM.
2. *Task.* For the test, a complex temporal task was chosen outside the domain the technology was created for, with published rules and an independently verifiable answer.
3. *Requirements.* The task imposes six requirements: revision on late data, justifications, distinguishing "unknown" from "no", state at a past moment, several time scales, linked models.
4. *Implementation.* All six requirements are implemented in 466 lines of rules in BSL using only general-purpose operators. The engine has no domain-specific facilities and there is no external solver; external scripts prepare and feed the data, write clock ticks and read the log.
5. *Comparison.* The criterion of comparison is where recomputation is executed, where the previous answer is stored and who records the justifications. The advantages of BSL are the absence of application recomputation code and the preservation of history on revision; the limitations are lower execution speed and the sensitivity of some conclusions to the arrival order of records. Two limitations do not concern the language as such: built-in temporal facilities are absent in the current version, and independence of the outcome from the arrival order of records is a property of the model.
6. *LLM.* The models, scripts and checks were written by LLM agents. An executable model gives the agent a check on the graph of results; errors that the static validator does not catch are found by graph coverage analysis and by runs with a changed order of records, and the modeling rules that are formulated are fixed in the language specification.
7. *Further work.* The test did not cover three properties that matter for the claim of generality: competing explanations, inference by exclusion and confirmation by a future event. All three are needed in the next planned task—the assessment of drug-induced liver injury (DILI): several suspected causes exist simultaneously as hypotheses; "no other cause found" is a conclusion with a search horizon; the causality assessment is refined by the course after the drug is withdrawn—an event that does not yet exist at the moment of the conclusion. The reference benchmark is the published RUCAM causality scale and an independent implementation. The risk is in the data: the demonstration sample contains only a handful of such cases, and the full dataset requires access. Outside medicine, the same test with a pinned engine build is offered by tasks with a similar temporal structure: accounting for the downtime of an industrial line from telemetry and late-arriving repair reports, and recalculation of obligations when past transactions are corrected and the version of the rules changes.

# References and open sources

# Appendices

## Appendix A. Comparison with competing technologies

### Classes of solutions

| Class of solutions | What it solves | What is left to the developer in the scenario of § 5 |
| --- | --- | --- |
| Stream processing and incremental computation—Dataflow Model, Flink, Kafka Streams, differential dataflow, DBSP, Materialize [16, 17] | Event time, windows, re-emission of results; derived collections are recomputed from changes to inputs. | The allowed-lateness horizon; access to a previously issued answer and to its justifications. |
| Temporal and versioned databases—SQL:2011, XTDB, Datomic [18, 19] | Version history and queries to a past state; two times of a fact. | Producing a new version of a derived value when a source fact changes. |
| Event logic and complex event recognition—Event Calculus, RTEC/RTECinc, Drools, Esper, FlinkCEP [12, 20] | Revision of recognized intervals on late or corrected input within a window. | Querying the answer that was in effect before the revision. |
| Truth maintenance and data provenance—TMS, Soufflé, W3C PROV [21, 22, 23] | Linking conclusions to justifications; proof trees; a vocabulary for describing provenance. | Time, version history, computing the values themselves. |
| Semantic technologies—RDF/OWL with SWRL and SHACL Rules, RDF streams [24, 25] | A shared vocabulary; inference of new statements; windowed queries. | Revising or retracting an inferred statement when the input data change; the rule executor is chosen separately. |
| Temporal abstraction and clinical standards—KBTA/RÉSUMÉ, FHIR with CQL, openEHR, Arden Syntax [14, 26, 27] | RÉSUMÉ builds interval concepts from dated observations, and abstractions over abstractions. The standards structure records and their versions. | Versions of conclusions rather than of records; state as of the time of issue. |
| Definition libraries and log analysis—*mimic-code*, OHDSI, process mining [28, 29] | Reproducible calculation over a finished history. | The sequence of answers as records arrive. |
| General-purpose platforms—Palantir Foundry Ontology, Camunda with BPMN/DMN, Event Sourcing/CQRS [30, 31, 32] | Typed objects and actions; processes; reconstruction of state by projecting a log. | Recomputation on a correction of the past is done by a function, handler or projection—application code. |

## Matrix by requirement

The ratings are based on primary sources, not on experiment (except the rows for this project). *yes*—a facility of the system itself; *part.*—present with a limitation; *eng.*—can be built on top; *no*—not addressed by the solution or not described; *n/v*—not verified. The table gives one or two representatives of each class.

| Solution | R1 | R2 | R3 | R4 | R5 | R6 |
| --- | --- | --- | --- | --- | --- | --- |
| boldsea/BSL (this project) | yes[1] | yes[2] | yes | yes[3] | yes | yes |
| Apache Flink | part. | no | no | part. | part. | part. |
| Differential dataflow | yes | no | no | part. | n/v | yes |
| Truth maintenance (Doyle) | yes | yes | n/v | n/v | no | part. |
| SQL:2011, XTDB | yes | no | no | yes | part. | eng. |
| Python table (this project) | eng. | part. | eng. | yes | part. | eng. |
| Drools with Fusion | part. | part. | n/v | no | part. | part. |
| RTEC / RTECinc | yes | n/v | n/v | n/v | part. | n/v |
| FHIR with CQL | part. | part. | part. | part. | yes | no |

[1] Except where conclusions depend on arrival order (§ 6.4, limitation 3).
[2] With gaps (§ 6.4, limitation 2).
[3] The engine's log plus the replayer's operation numbers and an external filter.

Each requirement taken separately is implemented in one class or another of existing systems, often more efficiently than in BSL. A simultaneous "yes" for R1, R2 and R4 was not found in the sources considered (for truth maintenance systems R4 is not verified): where revision is automatic, the previous conclusion is replaced; where history is kept, recomputing conclusions is left to application code.